\documentclass[conference]{IEEEtran}
\usepackage{times}

\usepackage[numbers]{natbib}
\usepackage{multicol}
\usepackage[bookmarks=true]{hyperref}
\usepackage{graphicx}
\usepackage{amsmath,amssymb}
\usepackage{booktabs}
\usepackage{xcolor}
\usepackage[capitalise,nameinlink]{cleveref}
\usepackage{capt-of}
\usepackage{wrapfig}
\usepackage{stfloats}

\usepackage{tikz}
\usetikzlibrary{positioning,arrows.meta,fit,calc,backgrounds,decorations.pathreplacing,shapes.geometric}

\definecolor{bpOurs}{RGB}{0,114,178}      
\definecolor{bpPrior}{RGB}{213,94,0}      
\definecolor{bpData}{RGB}{0,158,115}      
\definecolor{bpAccent}{RGB}{230,159,0}    
\definecolor{bpGray}{RGB}{110,110,110}    
\definecolor{bpLight}{RGB}{238,238,238}   
\colorlet{bpOursFill}{bpOurs!18}
\colorlet{bpPriorFill}{bpPrior!15}
\colorlet{bpDataFill}{bpData!15}

\tikzset{
  bp/base/.style   ={draw=black!70, line width=0.5pt, rounded corners=2pt, align=center,
                     font=\sffamily\scriptsize, minimum height=0.6cm, inner sep=3pt},
  bp/module/.style ={bp/base, fill=white},
  bp/frozen/.style ={bp/base, fill=bpLight, draw=bpGray, text=black!80},
  bp/ours/.style   ={bp/base, fill=bpOursFill, draw=bpOurs, line width=0.7pt},
  bp/prior/.style  ={bp/base, fill=bpPriorFill, draw=bpPrior},
  bp/data/.style   ={bp/base, fill=bpDataFill, draw=bpData},
  bp/todo/.style   ={bp/base, dashed, draw=bpGray, text=bpGray},
  bp/flow/.style   ={-{Latex[length=1.6mm]}, line width=0.6pt, black!75},
  bp/note/.style   ={font=\sffamily\tiny, text=bpGray, align=center},
  bp/panel/.style  ={font=\sffamily\footnotesize\bfseries, anchor=west},
  bp/frame/.style  ={draw=black!70, fill=white, line width=0.4pt},
}

\newif\ifanonymous
\newif\ifappendix
\ifdefined\SUBMISSION \anonymoustrue \appendixfalse \else \anonymousfalse \appendixtrue \fi

\ifanonymous \renewcommand{\href}[2]{#2} \fi
\hypersetup{pdftitle={HATSUNE: Human-Reset-Aware Temporally Local Residual Policy for Online VLA Adaptation}, pdfauthor={}}

\begin{document}

\title{HATSUNE: Human-Reset-Aware Temporally Local\\Residual Policy for Online VLA Adaptation}

\ifanonymous
\author{Author Names Omitted for Anonymous Review. Paper-ID 320}
\else
\author{\authorblockN{Kaneyoshi Hiratsuka}
\authorblockA{Kyoto University}
\and
\authorblockN{Satoshi Yamamori}
\authorblockA{Kyoto University}
\and
\authorblockN{Jun Morimoto}
\authorblockA{Kyoto University}}
\fi

\maketitle

\begin{figure*}[!b]
\centering
\includegraphics[width=\textwidth]{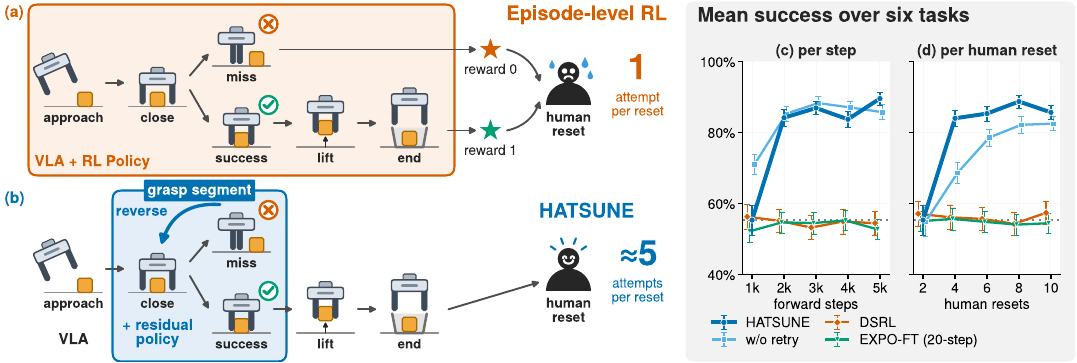}
\caption{\textbf{HATSUNE learns only in the grasp segment and repeats it.}
(a)~Episode-level RL acts on every chunk with one reward per episode.
(b)~HATSUNE edits the VLA only in the grasp segment and retries misses via reverse replay.
(c)~Segment learning with the geometric reward outperforms episode-level RL per step (H1+H1a).
(d)~Retries raise success per human reset (H2). Means over six tasks and three seeds with 95\% bootstrap CIs; dotted: base VLA.
}
\label{fig:overview}
\end{figure*}

\begin{abstract}
Vision-language-action (VLA) models provide a promising foundation for generalist robotic manipulation, yet their adaptation through online reinforcement learning remains costly in robot interactions and human resets.
Existing approaches typically optimize policies at the episode level, although failures of pretrained policies often arise within short, temporally localized segments of otherwise successful behaviors.
We hypothesize that exploiting this temporal locality can improve the sample efficiency of online adaptation, while repeatedly practicing these segments can reduce reliance on human resets.
To test this hypothesis, we present HATSUNE, a temporally localized residual policy learning framework that concentrates learning on grasp segments identified through the VLA's own action predictions.
The key idea is to leverage temporal localization to enable dense geometric feedback and autonomous retries through reverse replay, while preserving pretrained behaviors outside the targeted segments.
This enables informative experience collection without repeatedly executing entire tasks or requiring task-specific reset procedures.
Experiments on six LIBERO-Plus tasks show that HATSUNE raises success within four human resets and outperforms DSRL and EXPO-FT by 14–63 points on five tasks. Ablation studies confirm that temporal localization is most effective when coupled with dense geometric feedback, while segment repetition consistently improves sample efficiency per human reset. These results demonstrate that exploiting temporal locality enables both informative feedback and autonomous practice, substantially reducing the human effort required for online VLA adaptation.
\end{abstract}

\IEEEpeerreviewmaketitle

\section{Introduction}
\label{sec:intro}

Recent advances in vision-language-action (VLA) models have enabled robots to perform a wide range of manipulation tasks with a single policy~\cite{pi0,pi05}. However, pretrained VLAs remain susceptible to failures under deployment conditions not adequately covered by their training data~\cite{vlafailures,failingforward}. Collecting additional expert demonstrations for every such condition is difficult to scale, motivating online reinforcement learning (RL) as a means for robots to improve their behavior through their own experience. A central challenge is how to achieve this adaptation with limited robot interactions and human resets while preserving the capabilities acquired during pretraining.

Existing methods for online VLA adaptation differ in how they modify pretrained policies. DSRL~\cite{dsrl} steers the latent noise of a frozen VLA, whereas EXPO-FT~\cite{expoft} learns corrections to action chunks and fine-tunes the VLA. Both methods, however, optimize behavior throughout the episode using task-level rewards. When a failure results from a slight misalignment during grasping, such rewards provide little information about which actions caused the failure. Moreover, episode-level experience collection typically requires a human to reset the environment after each task execution. Recent studies have explored learning at a finer temporal scale to address these limitations. However, PARTS~\cite{parts} relies on human-defined subtasks and task-specific programs, while ReFocus~\cite{refocus} relies on saved simulator states. How to exploit localized learning without such requirements remains an open question.

Our key insight is that failures of pretrained robotic policies are often temporally localized phenomena. Indeed, failure analyses of VLAs identify grasping errors as a dominant failure mode~\cite{vlafailures,failingforward}, where the outcome of an entire task can depend on a brief interaction between the gripper and the target object. What makes this observation particularly interesting is that temporal locality allows us to reconsider both how a policy learns from its failures and how it acquires experience to correct them. First, confining learning to failure-prone segments excludes transitions unrelated to the targeted failure and reduces the temporal scope of credit assignment. We therefore hypothesize that such temporal localization improves the sample efficiency of online adaptation (H1: temporal locality). Second, if the behavior to be corrected is localized in time, learning opportunities can be generated by repeatedly executing the relevant segment rather than the entire task. We hypothesize that such repetition improves learning efficiency with respect to the number of human resets (H2: segment repetition).

To investigate these hypotheses, we present HATSUNE (Human-reset-Aware Temporally local
reSidUal policy for onliNE VLA adaptation), a temporally localized residual policy learning framework for online VLA adaptation (\cref{fig:overview}). Focusing on grasping failures, HATSUNE identifies grasp segments from the VLA's own action predictions and confines residual policy learning to these segments. This particular instantiation of temporal localization also provides an opportunity to design informative rewards: within the grasp segment, the geometric relationship between the gripper and the target object serves as a common basis for evaluating grasp quality across tasks. Accordingly, we formulate an auxiliary hypothesis specific to this approach: dense geometric feedback within the grasp segment further improves learning efficiency (H1a: dense geometric feedback). HATSUNE computes this feedback from RGB-D observations and enables autonomous segment repetition through reverse replay of executed actions. We examine the three hypotheses on LIBERO-Plus through comparisons with existing online VLA adaptation methods and controlled ablation studies.

Our contributions are twofold: (i)~We identify temporal locality as a basis for constructing informative learning signals, providing a design principle for sample-efficient adaptation of pretrained robotic policies beyond episode-level optimization. (ii)~We establish localized practice as a means of decoupling corrective learning opportunities from full-task executions, opening a direction for online policy adaptation under limited human involvement.
\section{Related Work}
\label{sec:related}

\textbf{Online RL on pretrained policies.}
Direct fine-tuning of the VLA policy through online RL~\cite{conrft,expoft,simplevlarl,parl,riptvla} allows flexible adaptation of pretrained behaviors but does not explicitly preserve behaviors that do not require correction.
Latent-space RL~\cite{dsrl} exploits the multimodal action distribution of generative policies to select appropriate behavioral modes, whereas residual RL~\cite{resfit,residualrl,residualpolicy,policydecorator} directly corrects actions in the physical action space.
HATSUNE adopts residual RL to correct small end-effector misalignments and confines learning to grasp segments identified from the VLA's own action predictions.

\textbf{Grasp learning and reward design.}
QT-Opt~\cite{qtopt} learns grasping from scratch using over 580,000 grasp attempts with binary outcome rewards, while GVL~\cite{gvl} uses VLMs to estimate task progress.
HATSUNE instead leverages pretrained grasping capabilities and dense geometric rewards within grasp segments to correct grasping behavior with substantially fewer trials.

\textbf{Reducing human resets.}
Reset-free RL learns additional policies for restoring initial states~\cite{leavenotrace,resetfree}, while human-in-the-loop RL uses human interventions to facilitate learning~\cite{hilserl}.
Subtask-level learning reduces the need for full-task executions but requires manually specified subtasks and task-specific programs~\cite{parts} or access to saved simulator states~\cite{refocus}.
HATSUNE instead exploits the temporal locality of grasping and the limited scene changes during grasp attempts to enable autonomous retries through reverse replay, without learning reset policies or requiring task-specific reset procedures.
\section{HATSUNE}
\label{sec:method}


HATSUNE implements H1 via closure-gated residual edits (\cref{sec:gate}), H2 via reverse-replay retries (\cref{sec:retry}), and H1a via RGB-D geometric rewards and a structured critic (\cref{sec:reward,sec:learner}). All components share the grasp segment: the geometric reward is defined only near closure, and reverse replay succeeds because the segment is short.

\subsection{Problem setting}
\label{sec:setting}
A frozen VLA $\pi_b$ maps the instruction, a front and a wrist RGB image and the proprioceptive state to an action chunk, of which the robot executes the first $H$ actions. Each action $a_t=(a^{\mathrm{pos}}_t,a^{\mathrm{rot}}_t,a^{\mathrm{grip}}_t)$ commands an end-effector displacement, a rotation and the gripper. A residual policy adds a bounded edit $e_t\in[-\beta,\beta]^6$ to the six end-effector dimensions of $a_t$ and never edits the gripper. The goal is to raise task success with few human resets within a fixed budget of forward environment steps, in which the robot executes the policy; reverse-replay steps (\cref{sec:retry}) are not counted.

\subsection{Closure-gated segments (H1)}
\label{sec:gate}
Confining learning to the grasp requires a rule that finds the grasp segment in any task without labels, and the VLA's own gripper command provides one. A segment begins when the chunk predicted by the VLA contains a switch of the gripper command from open to closed. It ends with the chunk in which the closing command is executed, or after $K{=}5$ chunks. Inside the segment the executed action is $a_t+e_t$; outside it the robot executes the VLA's actions unchanged. After the segment, one more chunk runs without edits, and the grasp is judged at its end.

\subsection{Reverse-replay retries (H2)}
\label{sec:retry}
Attempting the same grasp again requires returning to the start of the segment, which otherwise needs a person. After a segment is judged, the robot replays the executed actions in reverse to just before the segment start and runs the VLA into the segment again. It retries after either outcome and stops once a success follows a failure or after five identical outcomes in a row; five consecutive failures end the episode. If any object has moved more than 10\,cm, the episode continues without retrying. A human reset is therefore needed only at the end of an episode, while each episode yields several grasp segments.

\subsection{Rewards computed from RGB-D (H1a)}
\label{sec:reward}
\begin{figure}[t]
\centering
\includegraphics[width=\columnwidth]{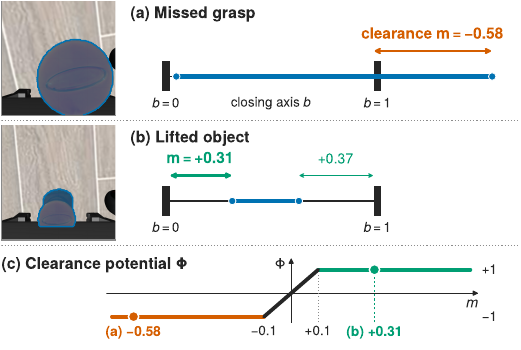}
\caption{
\textbf{The clearance potential grades a grasp before closure.}
(a),~(b) Wrist frames at closure on BBQ-Layout with SAM~3 masks (blue) for a missed and a lifted grasp: the object extent (\textcolor[RGB]{0,114,178}{\rule[0.45ex]{1.4em}{1.3pt}}) between the fingertips (\rule[-0.25ex]{2.2pt}{1.9ex}) and $m$, the smaller clearance of its two ends.
(c) $\Phi$ rises linearly with $m$ and saturates at $\pm1$ for $|m|\ge0.1$; the dots are the two grasps.
}
\label{fig:reward}
\end{figure}

A physical robot has no simulator state to grade a grasp, so all learning signals are computed from the front and wrist RGB-D images, the camera calibration and the forward kinematics (\cref{fig:reward}). At the first frame of an episode, a VLM (GPT-6.1-sol) marks the target object with one image point given the instruction; SAM~3~\cite{sam3} tracks the object in both cameras from this point, and F2G-Pose~\cite{f2gpose} estimates its pose from the wrist RGB-D image and mask, whose object center serves as the grasp point.

\textbf{Grasp outcome.} A segment succeeds when the closing command has been issued, the fingers have stopped, and at least 20 points of the target mask lie between the fingers. The last step of an attempt receives 0 if the attempt succeeds and $-1$ otherwise, and the attempt ends there.

\textbf{Boundary clearance.} We back-project the target mask with the wrist depth image into the gripper frame and keep the points in a thin band around the finger plane. Along the closing axis, we express each point by its position $b$ in units of the finger opening, with the fingertips at $b{=}0$ and $b{=}1$, and take the 1st and 99th percentiles of $b$ as the two ends of the object. An end is counted once it has been seen as a true boundary of the object, not at the image border or at missing depth; $\mathcal{B}$ denotes the counted ends. The clearance $m$ and its potential $\Phi$ are
\begin{equation}
m=\min_{b\in\mathcal{B}}\min(b,\,1-b),\qquad \Phi(m)=\mathrm{clip}(m/m^\ast,-1,1),
\label{eq:clearance}
\end{equation}
so $m$ is the distance of the worst counted end from its nearer fingertip, negative outside. With a margin $m^\ast{=}0.1$, $\Phi$ reaches $+1$ or $-1$ once this end lies $m^\ast$ inside or outside the fingertips (\cref{fig:reward}c), and is $0$ when no end has been counted. With $m_t$ and $\Phi_t$ the values at step $t$ and $\gamma$ the discount factor, $\Phi$ enters the reward of step $t$ through
\begin{align}
r^{\Phi}_t&=\gamma\Phi_t-\Phi_{t-1}+\Phi(m_t+\Delta m_t)-\Phi(m_t),\label{eq:phireward}\\
\Delta m_t&=\textstyle\sum_{i=1}^{6} g_i\,f_i\,e_{t,i}.\notag
\end{align}
The first difference is a shaping term, which alone leaves the optimal policy of the segment task unchanged~\cite{ng1999}, and the second credits the edit itself with the change of clearance it causes. In the predicted change $\Delta m_t$, $e_{t,i}$ is the $i$-th component of $e_t$; the sensitivity $g_i$ is the finite-difference change of the clearance when the gripper frame is shifted along command dimension $i$; and $f_i$ is the fraction of a command that the controller realizes by the next step, measured once from logs, with $f=(f_1,\dots,f_6)$.

\textbf{Grasp-point distance.} A third term rewards the edit by the reduction of the distance $d_t$ between the finger center and the estimated grasp point, $-(d_{t}^{\mathrm{edit}}-d_t)/\lambda_d$, where $d_t^{\mathrm{edit}}$ is the distance after the finger frame is shifted by $f\odot e_t$ (element-wise product) and $\lambda_d{=}1$\,cm. At the end of a segment, a penalty $\lambda_r\|\sum_t e^{\mathrm{rot}}_t\|^2$ on the net rotation of the edits, with $e^{\mathrm{rot}}_t$ the rotation part of $e_t$ and $\lambda_r{=}0.03$, discourages turns of the gripper that tip the object over.

\subsection{Learner (H1a)}
\label{sec:learner}
For a critic that predicts the return directly, the effect of a millimeter-scale edit is buried in the noise of the return. HATSUNE therefore trains SAC~\cite{sac} with an ensemble of ten critics that receive the VLA action and the edit as separate inputs, and gives each critic the structure of the reward,
\begin{equation}
\begin{split}
Q(s,e)={}&V(s)+\tau_d(s,\delta)^{\!\top}(f\odot e)\\
&+\mathrm{clip}\big(\hat\phi(s)+\tau_m(s)^{\!\top}(f\odot e),-1,1\big)-\hat\phi(s),
\end{split}
\label{eq:critic}
\end{equation}
where the state $s$ contains the observation and the VLA action, $V$ is trained by $n$-step temporal-difference learning ($n{=}10$, $\gamma{=}0.99$), $\hat\phi$ regresses the potential $\Phi$, and the heads $\tau_m$ and $\tau_d$ output one sensitivity per command dimension so that $\tau_m^{\top}(f\odot e)$ and $\tau_d^{\top}(f\odot e)$ regress the difference and distance terms of each step. Only $\tau_d$ receives the estimated offset $\delta$ from the finger center to the grasp point. In words, the critic adds to the value of the state the predicted effect of the edit on the two geometric terms, so its gradient with respect to $e$ points toward a larger clearance and a closer grasp point even while the return is still uninformative. The actor sees only the front and wrist RGB images, the proprioceptive state, the edits summed so far in the segment and the VLA chunk, so the geometry needed for learning is not needed for acting.

\textbf{Training and inference.} The TD error of $Q$, whose target is the $n$-step return plus the discounted minimum of two randomly chosen target critics, updates only $V$, while $\hat\phi$, $\tau_m$ and $\tau_d$ regress the observed potential and the difference and distance terms. The actor maximizes the ensemble mean of $Q$ with the entropy term of SAC and an edit penalty $\lambda_e\|e/\beta\|^2$. Both are updated at the end of every episode. At evaluation, the actor outputs its mean edit and the robot does not retry.

\begin{figure*}[t]
\centering
\includegraphics[width=\textwidth]{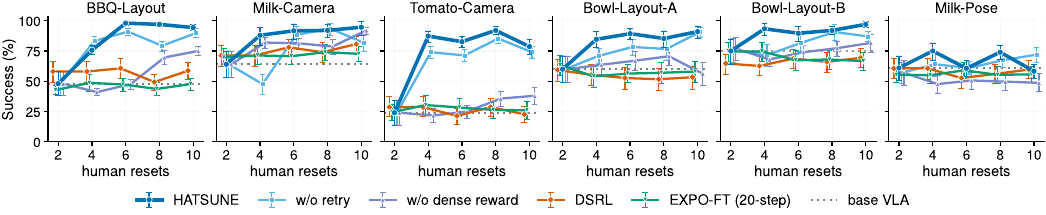}
\caption{
\textbf{Success out of 100 evaluation episodes vs. human resets} (mean over three seeds, 95\% bootstrap CI over 50 initial states; dotted: base VLA).
HATSUNE improves within a few resets where episode-level RL does not.
}
\label{fig:curves}
\end{figure*}

\begin{table*}[t]
\centering
\caption{Success after 5,000 forward steps and failures at the grasp}
\label{tab:results}
\footnotesize
\setlength{\tabcolsep}{5pt}
\begin{tabular}{lcccccc}
\toprule
Success (\%) $\uparrow$ & BBQ-Layout & Milk-Camera & Tomato-Camera & Bowl-Layout-A & Bowl-Layout-B & Milk-Pose \\
\midrule
Base VLA & 48 & 64 & 24 & 60 & 75 & 61 \\
HATSUNE & $\mathbf{95{\pm}7}$ & $\mathbf{92{\pm}5}$ & $\mathbf{87{\pm}7}$ & $\mathbf{92{\pm}7}$ & $\mathbf{99{\pm}1}$ & $\mathbf{73{\pm}8}$ \\
\quad w/o retry & $\mathbf{95{\pm}5}$ & $84{\pm}8$ & $79{\pm}4$ & $90{\pm}9$ & $96{\pm}7$ & $71{\pm}9$ \\
\quad w/o dense reward & $91{\pm}6$ & $87{\pm}9$ & $25{\pm}10$ & $52{\pm}1$ & $85{\pm}8$ & $51{\pm}5$ \\
\quad sparse segment & $61{\pm}6$ & $66{\pm}24$ & $49{\pm}20$ & $62{\pm}11$ & $81{\pm}13$ & $60{\pm}4$ \\
\quad sparse episode & $57{\pm}32$ & $71{\pm}12$ & $28{\pm}6$ & $65{\pm}3$ & $77{\pm}7$ & $52{\pm}12$ \\
DSRL & $53{\pm}12$ & $74{\pm}2$ & $29{\pm}6$ & $54{\pm}5$ & $66{\pm}4$ & $50{\pm}8$ \\
EXPO-FT (20-step) & $52{\pm}6$ & $71{\pm}12$ & $22{\pm}4$ & $58{\pm}4$ & $59{\pm}14$ & $54{\pm}7$ \\
\midrule
Never lifted $\downarrow$ & & & & & & \\
\midrule
\quad Base VLA & 33 & 33 & 61 & 40 & 22 & 29 \\
\quad DSRL & 29 & 15 & 54 & 45 & 29 & 29 \\
\quad EXPO-FT (20-step) & 35 & 22 & 58 & 39 & 32 & 31 \\
\quad HATSUNE & 0 & 4 & 8 & 8 & 2 & 29 \\
\bottomrule
\end{tabular}
\par\vspace{3pt}
\parbox{\textwidth}{\footnotesize Top: success of the policy that each run was executing at its 5,000th forward step, evaluated on 100 episodes, mean $\pm$ SD over three seeds; highest mean in bold. Bottom: evaluation episodes out of 100 in which the object is never lifted, for the checkpoint after ten human resets, mean over three seeds.}
\end{table*}
\section{Experimental Design}
\label{sec:design}


All runs start from the same VLA with a 5,000-forward-step budget. For H1+H1a, we compare against DSRL~\cite{dsrl} with its LIBERO settings and EXPO-FT~\cite{expoft} with its official LoRA fine-tuning, omitting human interventions. We run EXPO-FT with 20-step chunks to match all methods, and report its 8-step variant in the text since shorter chunks alter the base VLA's success. For H2, w/o retry lets the VLA continue after a failed segment. For H1a, w/o dense reward uses only the grasp outcome, as in PARTS~\cite{parts}, with a standard ensemble critic instead of \cref{eq:critic}. For H1 alone, two retry-free variants train this sparse learner: sparse segment edits only the grasp segment with the grasp outcome, whereas sparse episode edits every chunk with binary task success.

\textbf{Tasks and protocol.} We use six LIBERO-Plus~\cite{liberoplus,libero} tasks, each a LIBERO pick-and-place task under one perturbation, with the public $\pi_{0.5}$ policy fine-tuned on LIBERO~\cite{pi05}, which executes $H{=}20$ actions per chunk; edits are bounded by $\beta{=}0.1$ in normalized action units.
%
The tasks perturb LIBERO pick-and-place under a shifted camera (Milk-Camera, Tomato-Camera), rearranged objects (BBQ-Layout), a perturbed initial arm pose (Milk-Pose), or added clutter while picking a bowl from a cabinet drawer (Bowl-Layout-A/B; LIBERO-Plus Object 954, 877, 1898, 558 and Spatial 1809, 1830).
In each task most failures of the base VLA, the frozen VLA without edits, occur at the grasp. Every two resets, and at every 1,000 forward steps, the policy in use (a checkpoint) is evaluated on 100 episodes (50 fixed placements, each with two fixed noise seeds of the VLA). Within 5,000 forward steps, a run uses 10 to 16 human resets with retries (HATSUNE, w/o dense reward) and 17 to 38 without them (all other methods). All methods are trained on all six tasks with three seeds.

\begin{figure}[t]
\centering
\includegraphics[width=0.88\columnwidth]{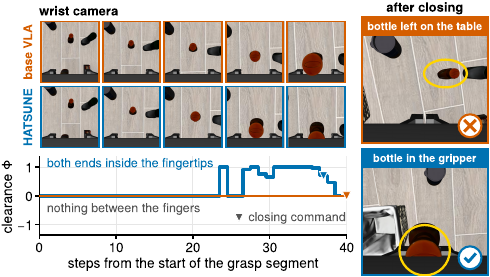}
\caption{
\textbf{First grasp segment from the same initial state on BBQ-Layout} (wrist camera; base VLA vs. HATSUNE at reset 10; circle: target).
The clearance potential $\Phi$ separates the grasps before closure ($\Phi=1$ vs. $\Phi=0$).
}
\label{fig:qual}
\end{figure}

\textbf{Implementation.} HATSUNE uses Adam (learning rate $3{\times}10^{-4}$, batch 64, target rate 0.005), $\lambda_e{=}0.01$, three gradient steps per new transition and a frozen ImageNet ResNet-18 as the actor's encoder; DSRL and EXPO-FT use their official hyperparameters.
%
\section{Results}
\label{sec:results}

\textbf{H1 and H1a together hold on five of the six tasks.}
From reset 4 on, HATSUNE exceeds DSRL and EXPO-FT (20-step) at every checkpoint on BBQ-Layout, Milk-Camera, Tomato-Camera and both Bowl tasks, by 14 to 63 points (\cref{fig:curves}), although EXPO-FT also fine-tunes the VLA. After 5,000 forward steps, DSRL and EXPO-FT end at most 10 and 7 points above the base VLA and below it on three and four of the six tasks (\cref{tab:results}). The bottom of \cref{tab:results} shows where the difference arises: after ten resets, both baselines still fail to lift the object in 15 to 58 of 100 episodes on the five tasks, whereas HATSUNE fails to lift it in at most 8, while failures after lifting change by at most three episodes. One reward per episode does not tell the learner which edited chunk caused a missed grasp, while HATSUNE rewards every step of the grasp segment. Over the first 4,000 forward steps, w/o retry learns at least as fast as HATSUNE (\cref{fig:overview}c), so retries do not explain this gain. EXPO-FT with 8-step chunks also ends within 7 points of its own base VLA on all six tasks (bases from 34\% to 91\%). Milk-Pose is the exception: HATSUNE is only level with EXPO-FT at reset 6 and with DSRL at reset 10 (\cref{sec:limitations}).

\textbf{H1 alone is not clearly supported.}
With sparse rewards, confining the learner to the segment raises the six-task mean after 5,000 forward steps from 58\% to 63\% (base VLA 55\%), beyond the seed SD only on Tomato-Camera, whereas adding the geometric reward to the segment learner (w/o retry) reaches 86\% (\cref{tab:results}). The segment thus pays off mainly by making the geometric reward computable.

\textbf{H2 holds on the same five tasks.}
From reset 4 to the end of HATSUNE's budget, w/o retry is lower at 22 of the 28 checkpoints on the six tasks and varies more across seeds: on Milk-Camera one of its runs falls to 14\%, while every HATSUNE run stays at 86\% or more. Retries turn forward steps into grasp attempts rather than new episodes. A training episode yields 4.3 to 6.1 grasp segments with retries and 1.2 to 2.3 without them (BBQ-Layout, Milk-Camera, Tomato-Camera), so w/o retry learns from as many forward steps but spends them over 1.5 to 3.4 times as many resets. Reverse replay rarely disturbs the scene: only 30 of 780 failed segments went without a retry because an object had moved more than 10\,cm. On Milk-Pose, w/o retry exceeds HATSUNE at reset 10, which \cref{sec:limitations} traces to the retry rule.

\textbf{H1a holds on all six tasks.}
With the grasp outcome as the only reward, success is lower at every checkpoint from reset 4 on, and the gap is largest in the first resets (\cref{fig:curves}): on BBQ-Layout one seed falls to 0\% after four resets, below the base VLA, and Tomato-Camera stays below 40\% throughout the budget. A binary outcome scores every missed grasp alike, so it gives the actor no direction, and on Tomato-Camera, where the base VLA succeeds in only 24\% of episodes, most attempts return the same failure. The geometric reward separates a missed grasp from a successful one before closure (\cref{fig:qual}) and guides the actor from its first updates.

\section{Limitations and Stage 2 Plan}
\label{sec:limitations}

\textbf{Retrying a grasp that the edits cannot yet correct.} On Milk-Pose, all 38 HATSUNE training episodes ended after five failed attempts at the first grasp, so the critic never saw a success, whereas without retries 9 of 57 episodes succeeded. Reverse replay assumes that repeating a segment eventually yields a success; when every attempt fails, retries use up the episode and cut off later grasps. We will explore returning control to the VLA after repeated failures.

\begin{wrapfigure}{r}{0.42\columnwidth}
\vspace{-10pt}
\centering
\includegraphics[width=0.42\columnwidth]{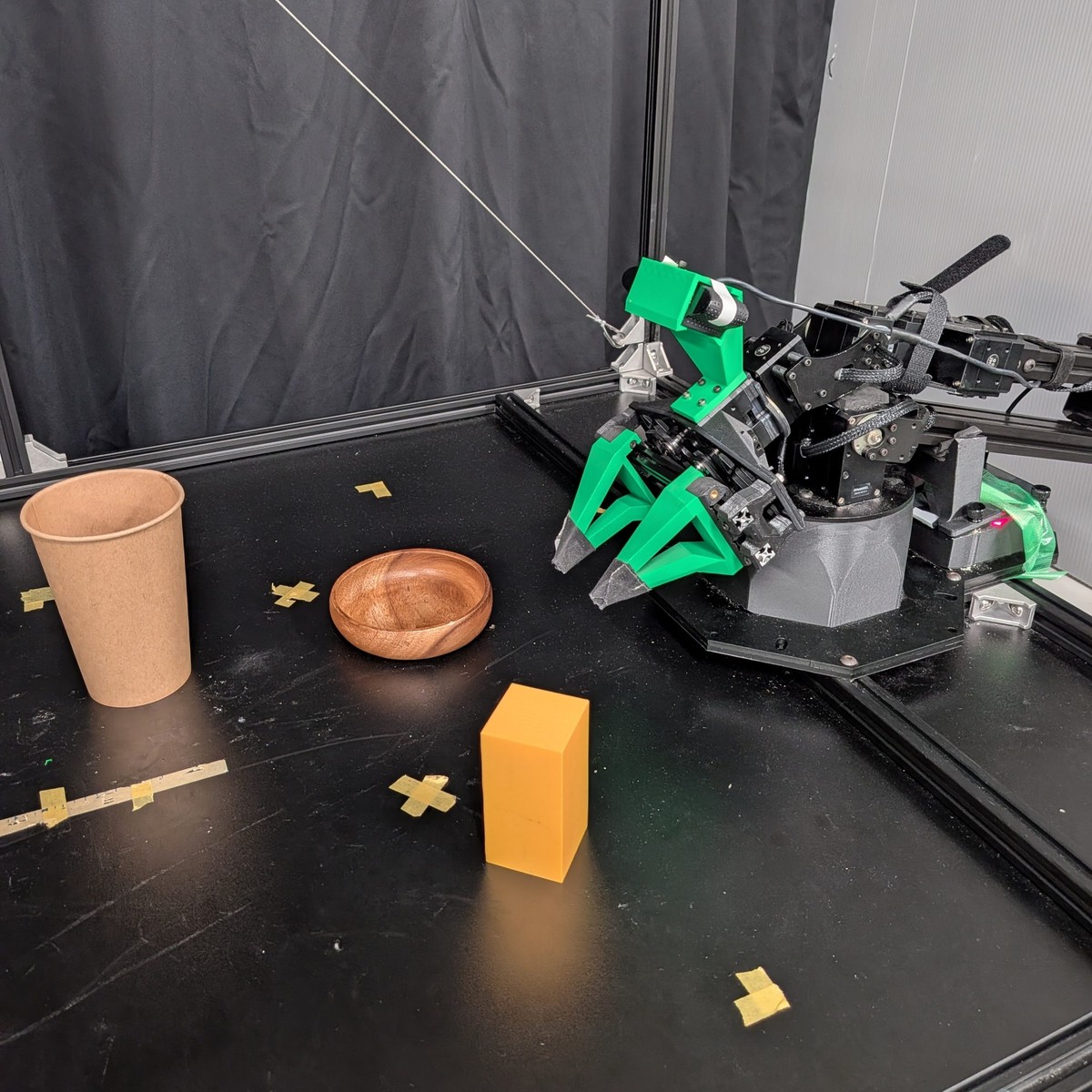}
\caption{The ViperX-300 setup for the planned physical-robot experiment.}
\label{fig:realrobot}
\vspace{-10pt}
\end{wrapfigure}
\textbf{Planned experiments.}
(i)~\emph{Another simulator and policy.} We will test H1, H2 and H1a with FLUX~3 Action~\cite{bfl2026flux3action}, a 7B world-action model pretrained mainly on video, on the tasks of the RoboLab simulation benchmark~\cite{robolab} whose failures occur at the grasp, against DSRL and EXPO-FT where they apply.
(ii)~\emph{A physical robot.} We will test H1 and H2 on a ViperX-300 arm with a wrist-mounted RGB-D camera (\cref{fig:realrobot}) against the frozen VLA and the strongest baseline with the same forward-step budget, and report how often reverse replay fails and the robot time it adds.



\section{Conclusion}
\label{sec:conclusion}

We presented HATSUNE, a temporally localized residual policy learning framework for sample-efficient and human-efficient online VLA adaptation. By concentrating corrective learning on grasp segments identified from the VLA's own action predictions, HATSUNE enables dense geometric feedback and autonomous segment repetition through reverse replay while preserving pretrained behaviors outside these segments.

Experiments on LIBERO-Plus demonstrated that temporal localization and dense geometric feedback jointly improve task success and sample efficiency over existing episode-level reinforcement learning methods on most tasks (H1 and H1a). Although the benefit of temporal localization alone (H1) was not clearly established under sparse rewards, dense geometric feedback (H1a) improved learning efficiency across all six tasks. Segment repetition (H2) further improved learning efficiency per human reset on five of the six tasks.

These findings highlight temporal locality as a basis for constructing informative learning signals and decoupling corrective learning opportunities from full-task executions, opening a path toward efficient online adaptation of generalist robotic policies with limited human involvement.

\clearpage  
\bibliographystyle{plainnat}
\bibliography{references}

\ifappendix
\clearpage

\section*{Appendix (internal; not part of the Stage~1 submission)}

\subsection{Hyperparameters}
\begin{table*}[h]
\centering\small
\caption{Hyperparameters shared by all methods and specific to HATSUNE.}
\begin{tabular}{p{0.2\textwidth}p{0.74\textwidth}}
\toprule
Base VLA & $\pi_{0.5}$ fine-tuned on LIBERO (public checkpoint), frozen; predicts 50-step chunks, of which 20 steps are executed \\
Episode length & at most 280 steps (Object tasks) and 220 steps (Spatial tasks) \\
Budget & 5,000 forward environment steps per run (reverse-replay, hold and run-up steps are not counted); three seeds per method and task \\
Updates & every method updates its networks only at the end of an episode and saves a checkpoint after every episode \\
Evaluation & (i) the checkpoint after every two human resets; (ii) the checkpoint in use at exactly 1,000, 2,000, 3,000, 4,000 and 5,000 forward steps, i.e., the one saved after the last episode that ended within that many steps. Each on 100 episodes (50 fixed placements $\times$ 2 fixed VLA noise seeds), with the mean edit, without retries and without computing rewards \\
\midrule
Edit & 6 end-effector dimensions (translation, rotation), $e=\beta\tanh(u)$ with $\beta{=}0.1$ per step in normalized action units; the gripper is not edited \\
Summed-edit limit & per axis $\pm 10$ (translation) and $\pm 0.5$ (rotation) on the edits summed within an attempt, reset to 0 at the start of every attempt \\
Segment & opens when the predicted chunk switches the gripper command from open to closed; ends with the chunk that executes the closing command, or after 5 chunks; one more chunk runs without edits and the grasp is judged at its end \\
Grasp judgment & closing command issued, fingers stopped, and at least 20 points of the target mask between the fingers \\
Rewards & grasp outcome 0 (success) or $-1$ at the last step of each attempt, which is terminal, minus $0.03\|\sum_t e^{\mathrm{rot}}_t\|^2$; until the gripper starts to close, shaping $\gamma\Phi_t-\Phi_{t-1}$ and difference $\Phi(m_t{+}\Delta m_t)-\Phi(m_t)$ of the clearance potential ($m^\ast{=}0.1$; points within 2\,cm of the finger plane; $h$ = 1\,mm or 0.01\,rad; $f$ = 0.21 for translation, 0.18 for rotation) and the grasp-point distance term $-(d^{\mathrm{edit}}_t-d_t)/\lambda_d$ ($\lambda_d{=}1$\,cm) \\
Critic & ensemble of 10 heads with the structure of \cref{eq:critic}; inputs: front and wrist RGB (128\,px, ResNet-18 with ImageNet weights), proprioceptive state, VLA chunk, and the VLA action and the edit as separate inputs; $\tau_d$ also receives the grasp-point offset from F2G-Pose; $n$-step TD ($n{=}10$, $\gamma{=}0.99$) with the minimum of two randomly chosen target heads \\
Actor & SAC with its own encoder (frozen ImageNet ResNet-18 up to layer 3 followed by a trained spatial softmax); inputs: front and wrist RGB (128\,px), proprioceptive state, edits summed so far in the attempt (divided by the limits), VLA chunk; no grasp point, mask or depth \\
Exploration & $x$ and $y$ translation: per-step independent Gaussian in $u$ with a learned, state-independent standard deviation, initially 1; the other four dimensions: gSDE with initial standard deviation 0.3 \\
Optimization & Adam, learning rate $3{\times}10^{-4}$, batch 64, target rate 0.005, replay buffer 40,000 transitions; per 20 new transitions, 3 updates of 20 critic and 20 actor gradient steps (3 gradient steps per transition); critic from 600 forward steps, actor from the fourth episode; initial temperature 0.001, target entropy $-3$; edit penalty $0.01\,\mathbb{E}\|e/0.1\|^2$ \\
Retry & after either outcome; stop when a success follows a failure or after 5 identical outcomes in a row; 5 consecutive failures end the episode; replay back to 10 steps before the segment start, hold 20 steps, then run the VLA into the segment; no retry if an object moved more than 10\,cm \\
Variants & w/o retry: no retries, the VLA continues after the judged segment; w/o dense reward: grasp outcome only and a standard ensemble critic; sparse segment: w/o dense reward without retries; sparse episode: the same learner on every chunk of the episode, with the task outcome 0 or $-1$ at the end of the episode (terminal) and the summed-edit limit applied over the whole episode \\
\midrule
DSRL & noise dim.\ 32, bound 1, batch 256, UTD 20, $\gamma{=}0.999$, updates after 50 chunks \\
EXPO-FT (20-step, 8-step) & LoRA on the VLA (rank 16 in the language model, 32 in the action expert), flow matching on the chunks of successful episodes, learning rate $2.5{\times}10^{-5}$, one step on 64 chunks after each update; no human interventions; 8 VLA samples + 8 edited candidates, Q-guided selection (2 of 10 heads), edit scale 0.2, translation and gripper edits, batch 64, UTD 20, 3 updates per episode, $\gamma{=}0.99$, updates after 3 episodes. The 20-step runs evaluated at exact forward steps are re-runs that keep the VLA's LoRA weights after every episode \\
\bottomrule
\end{tabular}
\end{table*}

\subsection{Tasks}
Task names, LIBERO-Plus task indices (0-based) and perturbation categories: Milk-Camera = Object-954 (camera viewpoint, difficulty 5; milk to basket), BBQ-Layout = Object-1898 (object layout, 5; BBQ sauce to basket), Tomato-Camera = Object-877 (camera viewpoint, 5; tomato sauce to basket), Milk-Pose = Object-558 (robot initial state, 5; milk to basket), Bowl-Layout-A/B = Spatial-1809/1830 (object layout, 4/4; black bowl from the top drawer of the wooden cabinet to the plate). Internal record of task selection (not for the paper): Spatial-1822 and Spatial-1825 (object layout, 5/5; same instruction) passed a two-stage screening on 11-24 but did not improve with three seeds (100-episode means at reset 10: 65 to 67 and 72 to 55), and were replaced on 11-25. Replacements were screened on 10 placements (base success 2 to 8 out of 10, at least two thirds of failures on the grasp side; 5 of 48 random candidates passed) and trained with one seed first. Spatial-1830 and Object-558 rose and were run with three seeds; Object-947 (camera, milk) did not rise (base 39/50, 21 to 35 at resets 4 to 12); Spatial-633 and Spatial-645 (camera, bowl next to the ramekin) raised lifting by about 20 points but not success, because more episodes failed after lifting (Spatial-645, three seeds: base 51, means 56 to 61).

\subsection{Perception accuracy}
On wrist frames recorded during training (128 px), against simulator ground truth: SAM~3 mask IoU median 0.95/0.94 (Milk-Camera/BBQ-Layout), 10th percentile 0.86/0.87; F2G-Pose grasp-point error along the closing axis median 2.0/1.9\,mm (87\%/93\% within 6\,mm), along the approach axis median 6/42\,mm. In closed-loop checks, the VLM point lay on the correct object in all episodes, and the estimated grasp outcome agreed with simulator contact in 20 of 20 segments. The VLM is OpenAI \texttt{gpt-6.1-sol}, queried through the API (November 2026) once per placement with the first front image at 1024 px and a fixed prompt that asks for one pixel inside each object the robot must pick up, returned as JSON; answers are cached per image.

\subsection{Data per reset}
Segments per training episode (one seed): HATSUNE 5.8, 4.3, 5.5 and w/o retry 1.7, 1.5, 1.9 on Milk-Camera, BBQ-Layout and Tomato-Camera. Forward steps per episode: 457, 309, 391 with retries and 147, 148, 164 without. Reverse-replay, hold and run-up steps per episode with retries: 200 to 600. Human resets used within 5,000 forward steps, per run over six tasks and three seeds: HATSUNE 10 to 16, w/o retry 18 to 38, w/o dense reward 10 to 15, sparse segment 17 to 38, sparse episode 17 to 37, DSRL 18 to 37, EXPO-FT (20-step) 18 to 37.

\subsection{Compute}
Training a HATSUNE run takes 40 to 60 minutes of wall-clock time on one 48\,GB GPU including perception; each 50-episode evaluation takes about 25 minutes. EXPO-FT samples nine VLA chunks per decision, fine-tunes the VLA, and takes 4 to 12 hours for 5,000 steps.

\fi

\end{document}